\documentclass[11pt]{article}

\usepackage[preprint]{acl}

\usepackage{times}
\usepackage{latexsym}

\usepackage[T1]{fontenc}

\usepackage[utf8]{inputenc}

\usepackage{microtype}
\usepackage{inconsolata}
\usepackage{graphicx}

\usepackage{amsmath}
\usepackage{amssymb}
\usepackage{mathtools}
\usepackage{amsthm}
\usepackage{subcaption}
\usepackage{booktabs}
\usepackage{tcolorbox}
\usepackage{listings}
\usepackage{tabularx}
\usepackage{colortbl}
\usepackage[capitalize,noabbrev]{cleveref}
\tcbuselibrary{skins,breakable,listings}

\graphicspath{{../ICML2026_E2M/}}

\newcommand{\gptlogo}{\includegraphics[height=2.0ex]{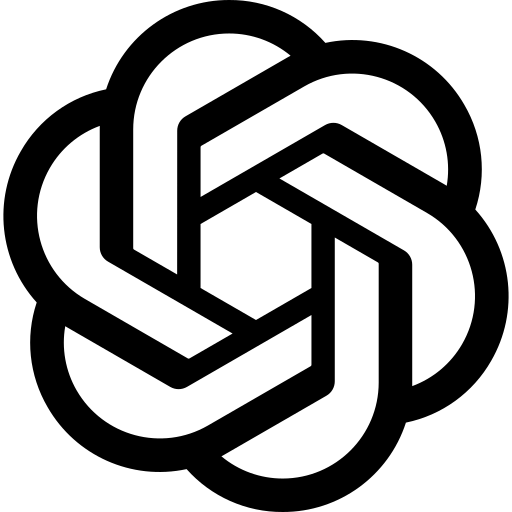}}

\newcommand{\geminilogo}{\includegraphics[height=2.0ex]{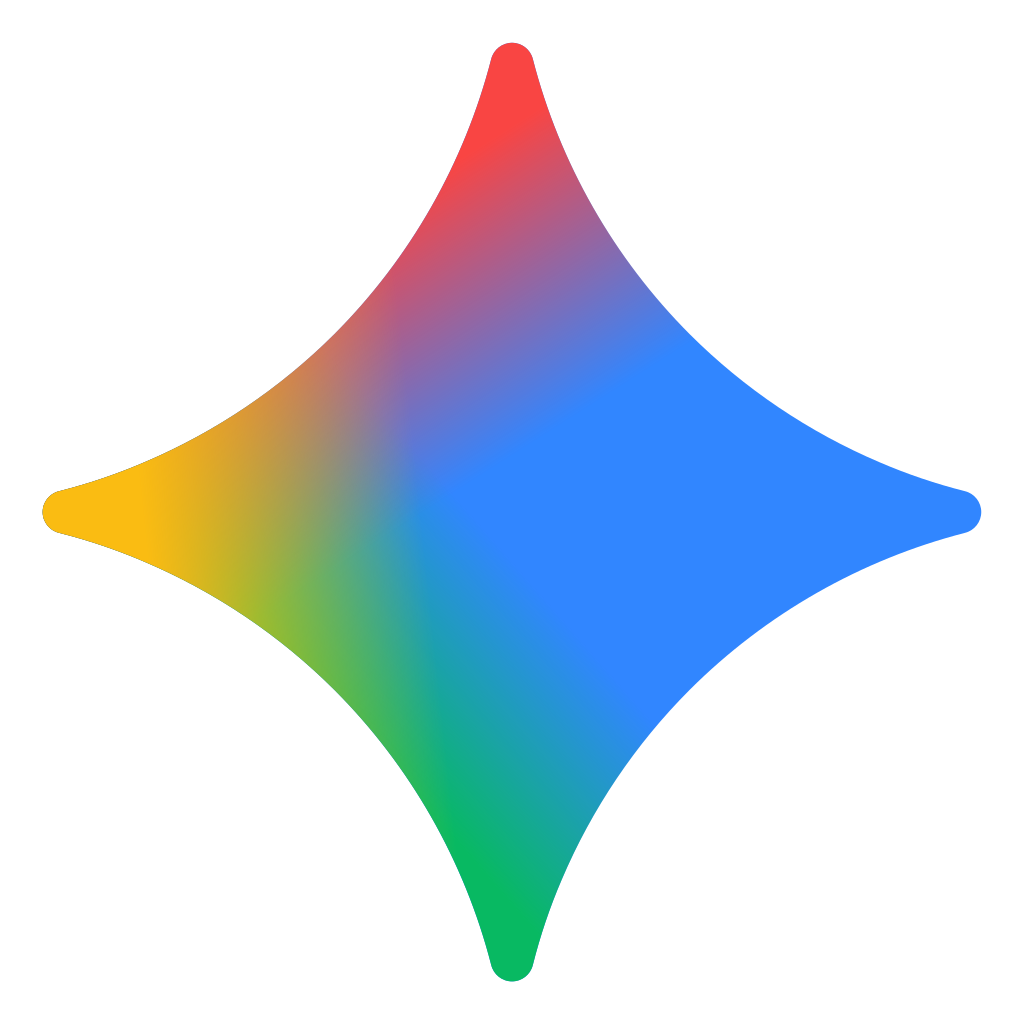}}

\title{E2Mem: Learning to Evolve Agentic Memory Efficiently via Reasoning within Semantic Boundaries}

\author{Haoyue Zhang\textsuperscript{1}\thanks{These authors contributed equally to this work.},
        Zeyu Liu\textsuperscript{1}\footnotemark[1], Jinghe Zhao\textsuperscript{1}, Hualei Zhang\textsuperscript{1}, Jie Zhang\textsuperscript{1}\thanks{\ Corresponding author.}, Song Guo\textsuperscript{1}\\
        \textsuperscript{1}The Hong Kong University of Science and Technology\\ 
        \texttt{\{hzhangex, hzhangfz\}@connect.ust.hk, xiaosong16.ma@connect.polyu.hk} \\
        \texttt{\{csejzhang@, songguo@cse\}.ust.hk}}

\begin{document}
\begin{NoHyper}
\maketitle
\end{NoHyper}

\begin{abstract}

Memory-augmented LLM agents leverage historical experiences and contextual knowledge to support robust long-horizon reasoning and interactions. However, existing RL-based memory agents face critical bottlenecks: memory construction often operates on pre-defined structures and isolated sentences or fixed-length chunks, ignoring cross-turn semantic dependencies and leading to severe redundancy and fragmentation.
To address these issues, we propose \textbf{E2Mem}, an efficient evolution paradigm for agentic memory via \textit{Reasoning within Semantic Boundaries}. 
E2Mem redefines the basic memory unit from isolated chunks to segments partitioned by semantic boundaries, ensuring semantic continuity and preserving information integrity during memory construction. 
Building upon these semantic boundaries, we introduce a reasoning-driven memory construction mechanism that empowers agents to autonomously explore optimal memory construction strategies, replacing rigid pre-defined constraints.
Finally, reinforcement learning (RL) is integrated to enhance the agent’s memory refinement capabilities.
Experimental results on the LongMemEval benchmark demonstrate that E2Mem achieves a 2.7$\times$ context compression ratio, substantially reducing memory cost while still outperforming strong baselines in accuracy (i.e., 4.1\%$\sim$47.0\% gains).

\end{abstract}

\section{Introduction}

Large Language Models (LLMs) have achieved remarkable success in many tasks, but their consistency in long-horizon interactions is bottlenecked by fixed context windows and the ``lost-in-the-middle'' problem \cite{guo2025deepseek, liu2024lost}. To address this, researchers rely on explicit memory mechanisms---external modules storing historical information \cite{maharana2024evaluating, packer2023memgpt}---enabling agents to maintain persistent states and accumulate experiences.

Current memory agents typically organize information via heuristic rules over turn-level or fixed-length chunks \cite{chhikara2025mem0}. Recently, frameworks like Memory-R1, MemAgent, and Mem-$\alpha$ \cite{wang2025mem, yan2025memory} introduced multi-turn Reinforcement Learning (RL) to automate memory management. While RL outperforms pure heuristics, existing methods still suffer from fundamental limitations in granularity and structural design.

\begin{figure*}[tbp]
\centerline{\includegraphics[scale=0.35]{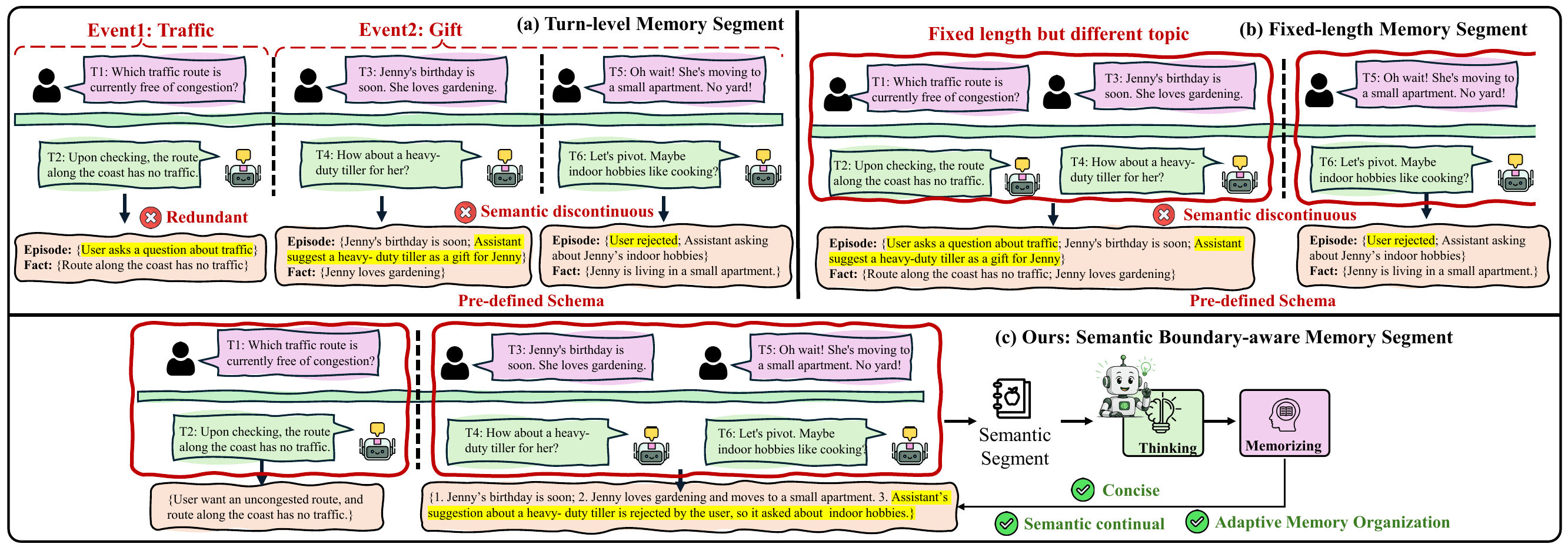}}
\caption{Comparison of memory construction paradigms. Existing methods rely on rigid boundaries such as \textbf{(a) Turn-level} or \textbf{(b) Fixed-length segmentation}, which ignore natural semantic boundaries, leading to redundancy and semantic discontinuity. In contrast, \textbf{(c) E2Mem introduces Semantic Boundary-aware Segmentation}, which dynamically aligns memory within complete semantic episodes, preserving the logical continuity of interactions while generating concise memory.}
\label{fig:comp}
\vskip -0.1in
\end{figure*}

Specifically, constructing memory at fixed granularities ignores natural semantic boundaries (Fig.~\ref{fig:comp}), disrupting conversational continuity. Forcing an RL agent to operate on these fragmented, truncated blocks yields noisy observation states, leading to two major issues: (1) \textbf{Inefficiency and redundancy}, as agents are forced to generate overlapping entries for disjointed pieces of the same topic, and (2) \textbf{Logical disconnection}, where cross-turn causal links are broken. Furthermore, existing works often confine agents to pre-designed schemas (e.g., \textit{{Profile, Facts, Episode}}), preventing them from autonomously evolving memory structures to fit varying scenarios.

Inspired by cognitive science, we argue that memory units should align with human-intuitive episodes to maintain semantic continuity, rather than being arbitrarily sliced \cite{zacks2007event, xu2021topic}. Moreover, representations should emerge through interaction, optimized end-to-end via task feedback \cite{hu2025memory}. Therefore, we shift from rigid partitioning to dynamic semantic boundaries, formulating memory curation as a self-reasoning sub-task. Grounded in this continuous, high-fidelity space, our RL agent efficiently learns a ``think-then-memorize'' policy to autonomously decide what to retain and compress.

In this paper, we introduce \textbf{E2Mem} (\underline{E}fficient \underline{E}volving \underline{Mem}ory), featuring three core components:
\textbf{(1) Lightweight Semantic Boundary-aware Segmentation}: We change the memory unit from rigid chunks to semantically continuous episodes. Instead of computationally heavy LLM-based parsing, we employ a lightweight similarity heuristic to demarcate boundaries. This maximizes efficiency while providing a sufficiently continuous semantic space for the RL agent.
\textbf{(2) Reasoning-driven Memory Construction}: We replace rigid schemas with an autonomous reasoning mechanism, enabling the agent to freely determine memory structures without predefined constraints.
\textbf{(3) Bi-level RL Optimization}: We optimize memory construction via multi-turn GRPO. To overcome the sparsity and query-bias of QA-based outcome rewards, we introduce dense, turn-level rewards focusing on compression efficiency and quality, drastically accelerating convergence and ensuring robust generalization.
Our main contributions are summarized as follows:
\begin{itemize}
\item We propose \textbf{E2Mem}, a novel framework integrating \textbf{semantic boundary-aware segmentation} with a \textbf{``think-then-memorize''} paradigm. This empowers agents to autonomously distill information into compact, high-quality representations within continuous semantic spaces.
\item We introduce multi-turn RL optimization via a \textbf{bi-level reward design}, combining sparse outcome signals with dense, query-agnostic turn-level rewards (balancing quality and efficiency) to overcome reward sparsity and prevent overfitting.
\item Empirical results on LongMemEval benchmark demonstrates that E2Mem achieves up to 2.7$\times$ compression, significantly reducing management costs while outperforming strong baselines in accuracy by 4.1\%$\sim$47.0\%.
\end{itemize}

\begin{figure*}[htbp]
\centerline{\includegraphics[scale=0.50]{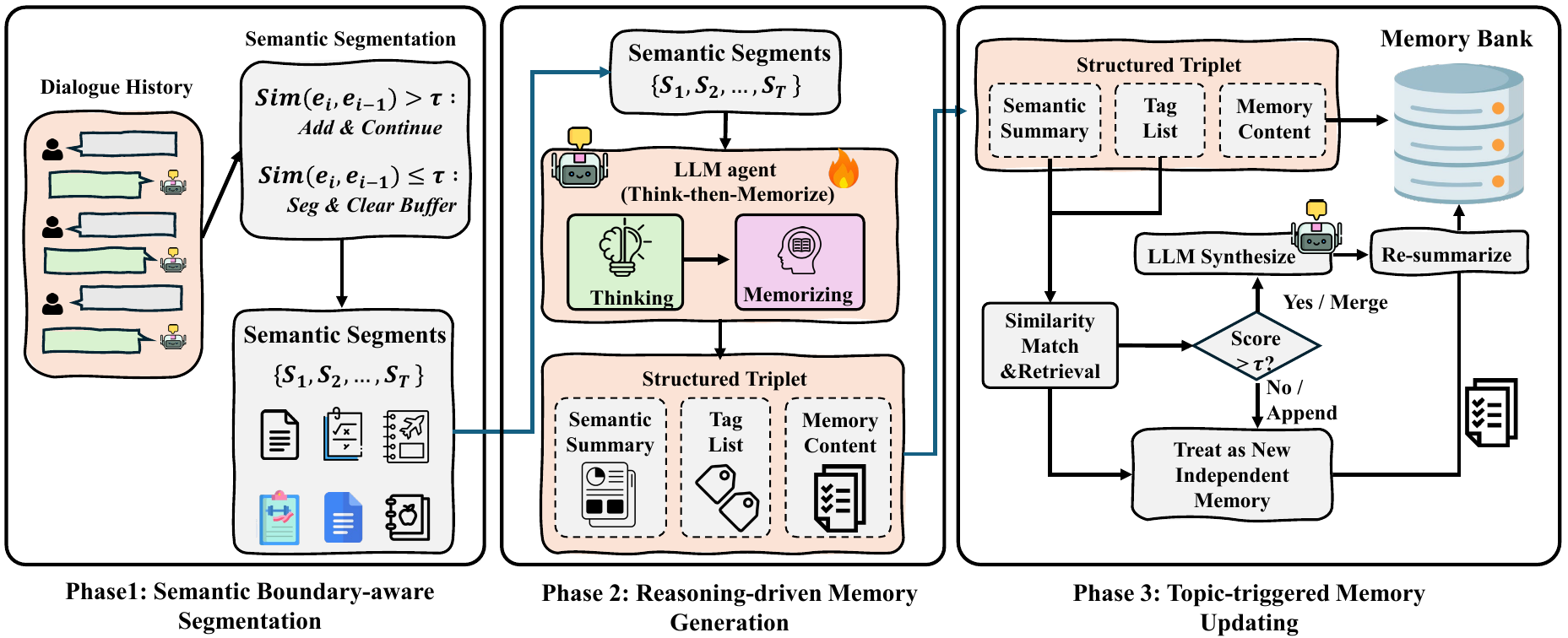}}
\caption{Overview of the E2Mem framework. It consists of three modules: (1) Phase 1: Semantic Boundary-aware memory segmentation partitions dialogue history into semantic segments; (2) Phase 2: Reasoning-driven memory generation generates memory triplets (Summary, Tags, Content) via ``Think-then-Memorize''; and (3) Phase 3: Topic-triggered memory updating uses topic-triggered memory merging to perform on-demand updates.}
\label{fig:E2M}
\end{figure*}

\section{Related Works}

\subsection{Heuristic Design for Agentic Memory Systems}
A series of works construct agentic memory systems using heuristic rules and predefined architectures. Mem0 \cite{chhikara2025mem0}, Zep \cite{rasmussen2025zep} and MIRIX \cite{wang2025mirix} employ fixed templates and retrieval pipelines, while MemGPT \cite{packer2023memgpt} and MemoryOS \cite{kang2025memory} control memory eviction through LRU policies or heuristic scores. To enhance structural reasoning, A-Mem \cite{xu2025mem}, G-Memory \cite{zhang2025g} and SGMem \cite{wu2025sgmem} organize memory into explicit graph structures. While these methods offer systematic advantages, their memory granularity, structural forms, and update strategies are mostly static and manually designed, lacking the ability to adaptively evolve based on task requirements and environmental feedback.
\subsection{RL-Optimized Memory Agents}
Distinct from heuristic systems, RL-optimized agents explicitly model memory management as a sequential decision-making problem. MemAgent \cite{yu2025memagent} and MEM1 \cite{zhou2025mem1} learn to generate summaries to control context length, while Memory-R1 \cite{yan2025memory}, Mem-$\alpha$ \cite{wang2025mem}, and Memory-as-Action \cite{zhang2025memory} incorporate operations (updating, appending, discarding) into a unified action space optimized by task rewards. However, most existing approaches still rely on predefined memory representations and fixed granularity. This constrains the exploration space for RL, making it difficult for agents to learn how to generalize and summarize memories in an efficient manner.
\subsection{Dynamic Context Segmentation}
In response to "semantic fragmentation," recent works explore dynamic context segmentation. SeCom \cite{pan2025secom} proves that segment-level units outperform traditional granularities, while LightMem \cite{fang2025lightmem}, EM-LLM \cite{fountas2024human} and Nemori \cite{nan2025nemori} propose dynamic segmentation based on attention, similarity, or surprise metrics. Although recognizing the significance of dynamic segmentation, they are still confined to heuristic processing pipeline designs, falling short of leveraging RL to further refine memory representations. Moreover, unlike methods relying on expensive LLM calls for fine-grained topic parsing, we argue that a roughly complete semantic boundary is enough for agents to learn continuous representations. We therefore utilize a lightweight similarity metric to define semantic boundaries, ensuring maximum efficiency.

\section{E2Mem Framework}
\label{sec:method_e2mem}

This section details the architecture and workflow of \textbf{E2Mem}. As shown in Fig.~\ref{fig:E2M}, the memory evolution contains three phases: \textbf{Semantic boundary-aware memory segmentation}, \textbf{Reasoning-driven memory generation}, and \textbf{Topic-triggered memory updating}.

We consider a memory construction task where an agent processes a long-horizon dialogue between a user and an assistant. The dialogue history is represented as $\mathcal{D} = \{(u_1,v_1), (u_2,v_2), \dots,(u_T,v_T)\}$, where $u_t$ denotes the user input and $v_t$ is the assistant's response. The objective of E2Mem is to transform the long-horizon dialogue $\mathcal{D}$ into a compact memory bank $\mathcal{M}$.

\subsection{Semantic Boundary-aware Segmentation}
\label{sec:seg}
To overcome the semantic fragmentation caused by fixed chunking, we partition the raw dialogue sequence $\mathcal{D}$ into a set of semantically coherent segments $\{S_1, S_2, \dots, S_T\}$. Unlike LightMem \cite{fang2025lightmem} and SeCom \cite{pan2025secom} which use powerful LLMs to detect topic boundaries for higher precision. However, in long-horizon interactions, invoking LLMs for step-by-step boundary detection introduces prohibitive computational costs. To maximize efficiency, we deliberately choose the lightweight \textit{cosine-similarity} metric. This simple heuristic provides a rough but semantically continuous block. The inevitable minor noises or imprecise boundaries from this lightweight approach are seamlessly handled by our downstream RL-driven reasoning agent, which learns to autonomously filter irrelevancies. Thus, E2Mem achieves optimal memory quality without paying the extra costs at the segmentation stage.

Specifically, for the $i$-th dialogue turn, we compute the cosine similarity of its embedding vector $\mathrm{sim}(e_i, e_{i-1})$. A boundary is defined when the semantic similarity drops below a pre-defined threshold. Importantly, threshold selection critically impacts segmentation quality. However, since semantic similarity between dialogue turns varies greatly across datasets, manually presetting a static threshold is often sub-optimal and complicated. Therefore, we utilize an automated search strategy to dynamically determine the optimal threshold per dialogue, as detailed in Appendix~\ref{app:segmentation}.


This process ensures that each segment $S_t$ is semantically self-contained and independent. 

\subsection{Reasoning-driven Memory Generation}
After receiving a segment $S_t$, E2Mem will extract critical information using a two-stage ``think-then-memorize'' mechanism. This prompts the agent to anticipate the future utility of the context and organize memory for high-fidelity compression. Together with our Bi-level Reward Design in Section \ref{sec:bi-level}, this proactive reasoning prevents the agent from overfitting to narrowly query-specific details. The generation process can be formalized as:
\begin{equation}
    (p_t,m_t) = \mathrm{LLM}_{agent}(S_t).
\end{equation}

\paragraph{Planning Phase (Thinking):} The agent first generates a reasoning trajectory $p_t$ to determine the organizational structure of the content (e.g., single vs. multiple items, token budget allocation, and information retention strategy). 

\paragraph{Generation Phase (Memorizing):} Guided by the planning trajectory $p_t$, E2Mem outputs a structured triplet $m_t = \langle s_t, g_t, c_t \rangle$:
\begin{itemize}
    \item \textbf{Semantic Summary ($s_t$):} A concise description of the core content within $S_t$.
    \item \textbf{Tag List ($g_t$):} A set of keywords reflecting the topic category (e.g., ``User Preference'', ``Travel'').
    \item \textbf{Memory Content ($c_t=\{c^i_t\}^{N_t}_{i=1}$):} The well-organized memory content (list), which contains $N_t (N_t \ge 1)$ distinct items.
\end{itemize}

Unlike traditional fixed memory structures, $c_t=\{c^i_t\}^{N_t}_{i=1}$ employs a flexible format that allows for multiple distinct memory items, adaptively organized by agent. This unconstrained format empowers the agent to construct memories in a concise and efficient manner through autonomous reasoning. Additionally, $s_t$ and $g_t$ capture topic-related metadata, which facilitate subsequent topic-triggered memory updates. Finally, the memory bank stores each memory item alongside its corresponding embedding, denoted as $\mathcal{M}_t = \{c^i_t, \mathbf{e}^i_t\}^{N_t}_{i=1}$.

\subsection{Topic-triggered Memory Updating}

To maintain the consistency and reduce the redundancy of the memory bank $\mathcal{M}_t$, the newly generated memory $m_t$ cannot be simply appended. Instead, it undergoes a similarity match against existing segments $\{m_1, \dots, m_n\}$. We define a retrieval function to find the segments that need to be updated by computing the semantic correlation:
\begin{equation}
    \mathrm{score}(m_t, m_i) = \mathrm{sim}\{(s_t, g_t), (s_i, g_i)\},
\end{equation}
where the function $\mathrm{sim}(x,y)$ calculates the cosine similarity between the embedding vectors of $x$ and $y$. Specifically, the semantic similarity between segments is computed based on the embeddings of their respective summaries $s_t$ and tags $g_t$. If $\mathrm{score} > \tau_{merge}$ (where $\tau_{merge}$ is the evolution threshold), a \textbf{Merge-update} is triggered. The agent synthesizes the retrieved memory contents $c_{old}$ with the new entry's contents $c_t$ to generate evolved memory content:
\begin{equation}
    c_{new} = \mathrm{LLM}_{agent}(c_{old}, c_t).
\end{equation}

The generated $c_{new}$ is then re-summarized with the updated memory contents to replace the original $m_{old}$. If $\mathrm{score} \le \tau_{merge}$, $m_t$ is treated as a new independent memory, the memory content will be directly appended to $\mathcal{M}_t$. This mechanism simulates the human cognitive process of memory consolidation, realizing on-demand information evolution.

%






\section{Learning to memorize: End-to-end RL Optimization}
\label{sec:rl_optimization}
While the E2Mem framework (Section~\ref{sec:method_e2mem}) defines the mechanisms for semantic boundary-aware memory segmentation and evolution, the optimal strategy for organizing memory remains challenging, i.e., determining \textit{what} to retain and \textit{how} to summarize. We formulate the entire optimizing process of memory construction and utilization as a multi-turn RL. To address the challenge of reward sparsity inherent in long-horizon reasoning, we propose a \textbf{Bi-level Reward Design}. Furthermore, we employ the multi-turn \textbf{Group Relative Policy Optimization (GRPO)} \cite{shao2024deepseekmath} to optimize the agent in an end-to-end manner.

\begin{figure}[tbp]
\centerline{\includegraphics[scale=0.47]{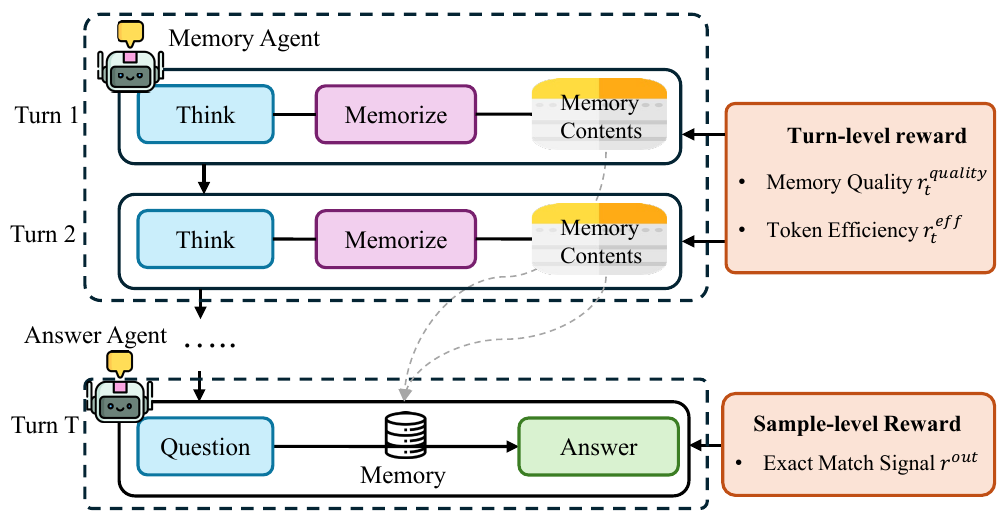}}
\caption{Illustration of the bi-level reward design for end-to-end multi-turn RL optimization of E2Mem.}
\label{fig:RL}
\end{figure}

\subsection{Problem Formulation}

At turn $t$, the agent receives the current semantic boundary-aware memory segment $S_t$ as inputs and execute an action $a_t = (p_t, m_t)$, where $p_t$ represents the reasoning trajectory and $m_t$ represents the generated memory content. Unlike prior works that limit the action space to discrete choices (e.g., add/delete) \cite{wang2025mem, yan2025memory}, E2Mem optimizes the complete reasoning chain.

\subsection{Bi-level Reward Design}
\label{sec:bi-level}
Relying solely on a final outcome reward yields a sparse reward signal, which is insufficient for guiding the agent through complex memory construction. We introduce a dense reward structure combining sample-level and turn-level reward signals, thereby enabling more expressive memory synthesis and finer-grained control over the information flow within the memory bank.

\paragraph{Sample-level Outcome Reward ($r^{out}$):}
As shown in Fig.~\ref{fig:RL}, the sample-level outcome reward is determined by evaluating the final memory through question-answering performance. We evaluate the agent's final answer $\hat{y}$ against the ground truth $y^*$ through the exact-match (EM) signals:
\begin{equation}
    r^{\mathrm{out}} = \mathrm{EM}(\hat{y}, y^*).
\end{equation}

It is worth noting that while our final evaluation employs an LLM-as-a-judge to align with existing methods, we deliberately utilize the stricter EM signal during training. This deterministic signal effectively prevents RL agents from reward hacking. 

\paragraph{Turn-level Process Reward ($r_t^{\mathrm{turn}}$):}
To provide immediate feedback on memory quality, we define a dense reward for each turn $t$. As shown in Fig.~\ref{fig:RL}, we evaluate the quality and efficiency of each turn's generated memory and then provide immediate rewards:
\begin{equation}
    r_t^{\mathrm{turn}} = \alpha \cdot r_t^{\mathrm{quality}} + \beta \cdot r_t^{\mathrm{eff}},
\end{equation}
where $\alpha,\beta \in [0,1]$ balances quality and efficiency of memory construction. To enhance the overall performance and responsiveness of the agent's retrieval mechanism, we utilize both the quality and efficiency of memory extraction as the primary reward signals.

\begin{itemize}
    \item \textbf{Memory Quality Reward ($r_t^{\mathrm{quality}}$):} This term measures whether the generated memory $m_t$ sufficiently covers the critical information in the raw context segment $\mathcal{S}_t$ (corresponding to $S_t$). We employ an external LLM as a judge to compute a coverage score:
    \begin{equation}
        r_t^{\mathrm{quality}} = \mathrm{Score}_{\mathrm{LLM}}(m_t, \mathcal{S}_t).
    \end{equation}
    Here, the external judging LLM will compare the extracted memory contents and the raw context, then give a overall score in terms of completeness, consistency and conciseness.

    \item \textbf{Token Efficiency Reward ($r_t^{\mathrm{eff}}$):} To penalize redundancy, we define an efficiency metric based on the compression ratio:
    \begin{equation}
        r_t^{\mathrm{eff}} = 1 - \frac{\sum_{i=N}^T\mathrm{len}(c^i_t)}{\mathrm{len}(\mathcal{S}_t)},
    \end{equation}
    where $r_t^{\mathrm{eff}}$ approaches one when the memory is concise and becomes non-positive if the memory fails to compress the input, effectively punishing verbose memory contents.

\end{itemize}

\begin{table*}[htbp]
  \centering
  \caption{ Comparison of performance and efficiency among E2Mem and other methods based on Qwen3-4B. Values in () denote the compression ratio relative to the raw context. \textbf{Bold} denotes the best result, \underline{underline} the second-best. (*The memory tokens is fixed up to 1024 tokens in MemAgent.)}
    \begin{tabularx}{\textwidth}{llXXXX}
    \toprule
    Method & Acc. (\%) & Input Tokens (k/sample) & Output Tokens (k/sample) & Mem. Tokens (k/sample)  & Agent Calls\newline(\#/sample) \\
    \midrule
    FullText & 60.6 & - & - & 116.7 & - \\
    Naive RAG   & 60.4 & - & - & 116.7 & - \\
    LightMem  & 71.6 & \textbf{121.7} & \underline{24.7} & \textbf{18.5 (-84.2\%)} & 177.8 \\
    A-Mem  & 74.1      &  1070.2     &   145.3    &      108.6 (-8.5\%)     & 989.3 \\
    MemAgent-7B  &31.2       &   134.2    &  \textbf{19.2}     &  1.02*     & \textbf{23.1}  \\
    Mem-$\alpha$-4B  & 41.2      &  \underline{125.1}     &  81.6     & \underline{40.2 (-65.6\%)}      & 247.0 \\
    \rowcolor[rgb]{ .751,  .751,  .751} E2Mem w/o RL & \underline{77.7}      &133.5       & 57.4      &  44.7 (-61.7\%)   & \underline{49.2}  \\
    \rowcolor[rgb]{ .751,  .751,  .751} E2Mem-4B w/ RL &   \textbf{78.2}   &    131.4   &    56.3   &    42.1 (-63.9\%)   &  54.7 \\
    \bottomrule
    \end{tabularx}%
  \label{tab:main-res}%
\end{table*}%

\subsection{End-to-End Optimization via Multi-turn GRPO}
The overall reward for a trajectory $\tau$ is defined as the sum of outcome reward and the average turn-level rewards:
\begin{equation}
    R(\tau) = r^{\mathrm{out}} + \frac{1}{T}\sum_{t=1}^T r_t^{\mathrm{turn}}.
\end{equation}
 
Our objective is to maximize the expected rewards $J(\theta) = \mathbb{E}_{\tau \sim \pi_\theta}[R(\tau)]$. We adopt multi-turn GRPO to optimize this objective efficiently. For each sample, we sample a group of $G$ trajectories $\{\tau_1, \dots, \tau_G\}$ from the current policy $\pi_{\theta_{\mathrm{old}}}$. The baseline for the advantage function is estimated using the group mean, reducing variance.

The advantage $A_{i,t}$ for the $t$-th step of the $i$-th sampled trajectory is computed as:
\begin{equation}
    A_{i,t} = \frac{R(\tau_i) - \mu_{\mathrm{group}}}{\sigma_{\mathrm{group}} + \epsilon},
\end{equation}
where $\mu_{\mathrm{group}}$ and $\sigma_{\mathrm{group}}$ are the mean and standard deviation of the returns $\{R(\tau_1), \dots, R(\tau_G)\}$.

The policy update objective is formulated as:
\begin{equation}
\begin{aligned}
    \mathcal{L}_{\mathrm{GRPO}}(\theta)  = & \mathbb{E}_{S \sim P(S), \{\tau_i\} \sim \pi_{\theta_{\mathrm{old}}}} \biggl[ \frac{1}{G} \sum_{i=1}^G \sum_{t=1}^{T_i} \\ &
    \min \bigl( \rho_{i,t} A_{i,t} , \\
    &\mathrm{clip}(\rho_{i,t}, 1-\epsilon, 1+\epsilon) A_{i,t} \bigr) \biggr] \\ & - \beta \mathbb{D}_{\mathrm{KL}}(\pi_\theta \| \pi_{\mathrm{ref}}),
\end{aligned}
\end{equation}
where $\rho_{i,t} = \frac{\pi_\theta(a_{i,t}|s_{i,t})}{\pi_{\theta_{\mathrm{old}}}(a_{i,t}|s_{i,t})}$ is the probability ratio, and $\mathbb{D}_{\mathrm{KL}}$ is the KL-divergence regularization term to ensure stable policy updates.

Through this end-to-end optimization, the E2Mem agent learns to balance the trade-off between information retention (Quality) and storage cost (Efficiency) within continuous semantic space.

\section{Experiments}

\subsection{Experimental Setup}

We evaluate E2Mem on the LongMemEval \cite{wu2024longmemeval} benchmark for long-horizon consistency. The RL-optimized E2Mem utilizes the open-source \textit{Qwen3-4B} models trained via GRPO, while a training-free variant leverages closed-source LLMs (\textit{GPT-4o-mini}, \textit{Gemini-2.0-Flash}). We compare our approach against heuristic-based (LightMem and A-Mem) and RL-based (Mem-$\alpha$ and MemAgent) baselines. The evaluations focus on both effectiveness (\textbf{Accuracy}) and efficiency (\textbf{Total I/O Tokens, Memory Tokens, and Agent Calls}). Exhaustive experimental details, including dataset statistics, training hyperparameters, and baseline settings, are deferred to Appendix \ref{app:exp_details}.

\subsection{Main Results}

We evaluate the effectiveness of E2Mem across open-weight models, focusing on the trade-off between retrieval accuracy and memory management efficiency (the evaluation across closed-source models is detailed in Appendix \ref{app:closed_source}). The comparative results are summarized in Tab.~\ref{tab:main-res}. 

\paragraph{Performance-Efficiency Trade-off.} 
E2Mem demonstrates a superior balance between computational cost and task performance. Compared to baseline \textbf{A-Mem}, which operates at a fine granularity, E2Mem dramatically reduces the overhead---cutting Total I/O Tokens and Agent Calls by $10\times$ to $20\times$, while simultaneously reducing the stored memory tokens by more than half. 
Since \textbf{LightMem} preprocesses the input tokens by LLMLingua's token reduction and \textbf{MemAgent} aggressively reduces the output tokens by scratchy summary, they sacrifice the integrity of memory in exchange for ultimate compression. In contrast, E2Mem maintains semantic integrity through semantic boundary-aware segmentation, thereby achieving a significantly more favorable trade-off. Furthermore, thanks to the on-demand nature of our topic-triggered updating mechanism, E2Mem minimizes the number of Agent Calls, ensuring that the overall runtime cost remains low without incurring significant latency.

\begin{figure}[t]
    \centering
    \begin{subfigure}[b]{0.23\textwidth}
        \centering
        \includegraphics[width=\textwidth]{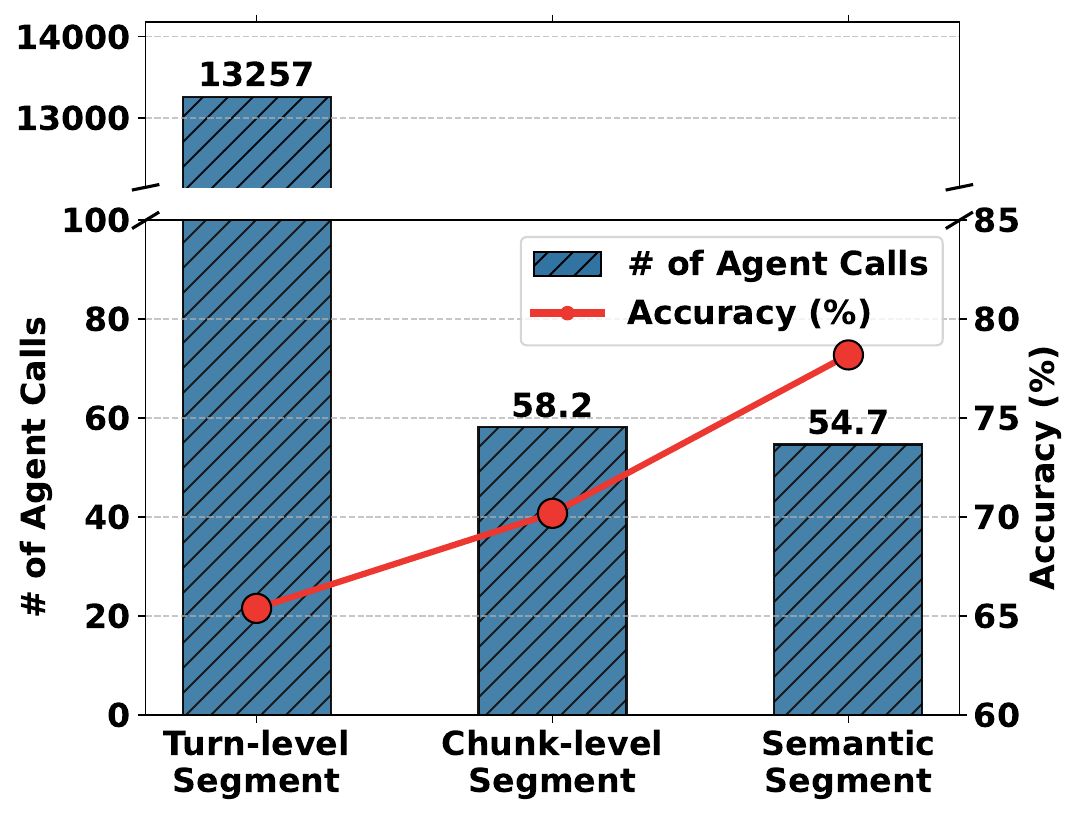}
        \caption{Acc vs. \# of Agent Calls}
        \label{fig:granularity_calls}
    \end{subfigure}
    \hfill 
    \begin{subfigure}[b]{0.23\textwidth}
        \centering
        \includegraphics[width=\textwidth]{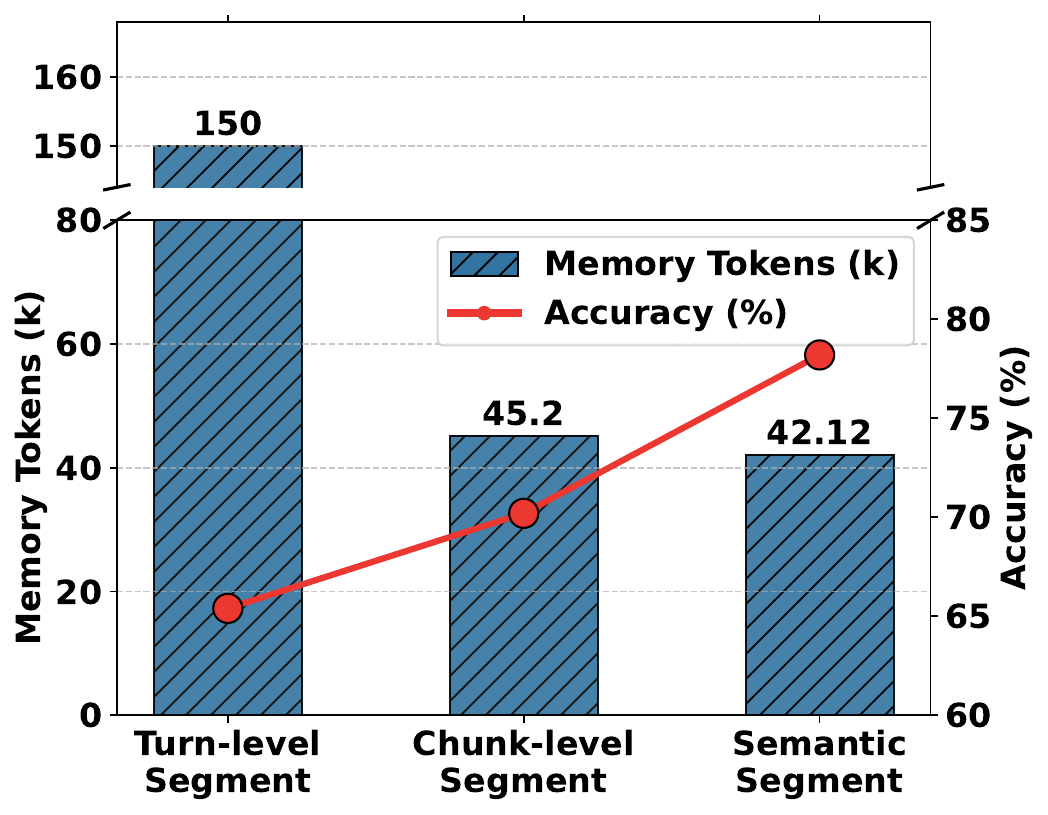}
        \caption{Acc vs. Memory Tokens}
        \label{fig:granularity_tokens}
    \end{subfigure}
    
    \caption{Comparison of memory construction across different granularities. Note that the Y-axis for Turn-level is truncated due to its extreme scale.}
    \label{fig:granularity_comp}
\end{figure}

\paragraph{Effectiveness of RL Optimization.} 
The impact of Reinforcement Learning is substantial. As evidenced by the results on Qwen3-4B, the RL-optimized E2Mem exhibits a significant performance boost. It not only outperforms all heuristic baselines by a large margin but also surpasses the performance of the closed-source variant (w/o RL). Remarkably, this accuracy gain is achieved alongside a massive reduction in storage cost---lowering memory tokens by over 60\% compared to the heuristic initialization. This confirms that the agent successfully learns to filter noise and distill core information through our bi-level reward signals. Notably, as illustrated in Appendix \ref{app:exp_details}, the average context length of the training set (LongMemEval-Oracle) is only $1/25$ of that in the evaluation dataset. This implies that the rollout during training involve only a few reasoning turns, whereas the inference process during evaluation extends to 30$\sim$50 turns. E2Mem's ability to sustain high performance despite this disparity highlights the significant scalability and length generalization of the proposed RL training paradigm.

\subsection{Ablation Studies}
\label{sec:ablation}

\paragraph{Fixed Memory Granularity vs. Semantic Boundary-aware Segmentation}

To investigate the impact of memory granularity on the efficiency and effectiveness of memory construction, we conduct a comparative analysis between traditional fixed-granularity methods and E2Mem's semantic boundary-aware segmentation. We compare three granularities: (1) \textbf{Turn-level}, which treats each dialogue turn as a memory unit; (2) \textbf{Chunk-level}, which uses fixed-length segments (2048 tokens); and (3) \textbf{Semantic Boundary-aware} (E2Mem), which dynamically determines boundaries based on semantic coherence. The results are illustrated in Fig.~\ref{fig:granularity_comp}. As shown in the experimental results, \textbf{Turn-level} approach suffers from extreme computational costs. While the \textbf{Chunk-level} approach significantly reduces the number of agent calls and memory footprint by aggregating content, it still relies on rigid boundaries that may split a single semantic event into different blocks. In contrast, our \textbf{Semantic Boundary-aware} segmentation achieves the highest efficiency and also achieves a substantial boost in performance. This improvement can be attributed to the fact that semantic boundary-aware units align with the natural semantic structure of human discourse. By providing semantically continuous context, E2Mem reduces the ``noise'' caused by cross-boundary fragmentation, allowing the RL policy to learn more effective summarization strategies within a stable and high-level action space. To further qualitatively analyze the effectiveness of semantic boundary-aware segmentation, we visualized cases from the LongMemEval dataset in Appendix \ref{appx:case} to compare the different memory constructions among the compared methods.

\begin{table}[t]
\small
\centering
\caption{Comparison of different semantic segmentation on E2Mem performance. Memory compression ratio (CR) = Memory Tokens / Raw Context Tokens.}
\label{tab:seg_ablation}
\begin{tabular}{lcc}
\toprule
\textbf{Method} & \textbf{Acc $\uparrow$ (\%)} & \textbf{CR $\downarrow$ (\%)} \\
\midrule
LLM-parsed & \textbf{78.6 (+0.4)} & \textbf{34.81} \\
Attention-based & 77.9 (-0.3) & 36.62 \\
Cos-sim (Ours) & \underline{78.2} & \underline{36.07} \\
\bottomrule
\end{tabular}
\end{table}

\paragraph{Impact of Different Semantic Segmentation Methods.}
As discussed in Section \ref{sec:seg}, we employ a simple, lightweight semantic similarity metric to detect semantic boundaries. Because the segments serve primarily to provide a reasonably intact semantic substrate for the RL agent to explore, highly complex and computationally expensive segmentation methods are essentially unnecessary. 
To validate this design, we evaluate the performance of E2Mem trained on data partitioned by various semantic segmentation strategies. As shown in Table~\ref{tab:seg_ablation}, in addition to our cosine similarity metric, we implement the Attention-based segmentation from LightMem and the LLM-parsed method from SeCom for comparison. 
The results indicate that the LLM-parsed method performs fine-grained boundary detection, yields the best training performance. However, this approach requires invoking an external LLM at each turn to determine boundaries, introducing a massive computational overhead, which completely outweighs the marginal performance gains achieved. Consequently, our lightweight cosine similarity metric proves to be the optimal configuration for E2Mem, elegantly balancing robust semantic continuity with operational efficiency.

\begin{table}[t]
\small
\centering
\caption{Comparison of memory representation formats.}
\label{tab:format_comparison}
\begin{tabular}{lcc}
\toprule
\textbf{Method} & \textbf{Acc $\uparrow$ (\%)} & \textbf{CR $\downarrow$ (\%)} \\
\midrule
Mem-$\alpha$ & 71.6 & 55.21 \\
E2Mem w/ Format & 72.8 & 48.62 \\
\textbf{E2Mem (Ours)} & \textbf{78.2} & \textbf{36.07} \\
\bottomrule
\end{tabular}
\end{table}

\paragraph{Fixed Memory Format vs. Reasoning-driven Memory Generation}

We evaluate the impact of memory representation formats on agent performance. Most existing memory agents, such as Mem-$\alpha$, constrain the action space to a pre-defined schema (i.e., core, semantic and episode memory). To isolate the benefits of E2Mem's reasoning-driven generation, we compare: (1) the baseline \textbf{Mem-$\alpha$}; (2) \textbf{E2Mem w/ Format (using Mem-$\alpha$'s Format)}; and (3) \textbf{E2Mem}. As shown in Tab.~\ref{tab:format_comparison}, E2Mem outperforms other methods on accuracy while simultaneously achieving the highest memory token compression. This demonstrates that rigid, human-designed schemas often act as a "bottleneck" for RL agents, limiting their ability to capture semantic information. By allowing the agent to first explore the reasoning trajectory (the ``think-then-memorize'' paradigm), E2Mem can adaptively determine which information is critical for long-term retention. Moreover, we also visualized cases from the LongMemEval dataset in Appendix \ref{appx:case} to further qualitatively analyze the effectiveness of reasoning-driven memory generation.


\paragraph{Analysis of Reward Function in RL: Impact of Dense Rewards.} To validate the effectiveness of our bi-level reward design, we conduct an ablation study on hyperparameters $\alpha$ (quality weight) and $\beta$ (efficiency weight). As shown in Tab.~\ref{tab:ablation_reward}, relying solely on the sparse outcome reward ($r^{\mathrm{out}}$ only) yields sub-optimal performance, as agent struggles to learn complex memory strategies without immediate feedback. Introducing turn-level rewards significantly alters the agent's behavior. Adding the efficiency term ($\beta=0.05$) effectively penalizes redundancy, reducing the compression ratio from 41.09\% to 32.74\%, though with only a marginal gain in accuracy. Conversely, incorporating the quality term ($\alpha=0.1$) encourages the agent to retain more information, boosting accuracy to 77.8\%.

\paragraph{Analysis of Reward Function in RL: Balancing Quality and Efficiency.} 
The default setting of E2Mem ($\alpha=0.1, \beta=0.05$) achieves the optimal trade-off. By jointly optimizing for both objectives, the agent learns to identify high-value information while discarding noise. This configuration achieves a high accuracy comparable to the quality-heavy setting, while maintaining a compact memory footprint. Heavily weighting quality ($\alpha=0.5$) yields diminishing returns, improving accuracy by only 0.2\% while significantly increasing storage costs. On the other hand, prioritizing efficiency ($\beta=0.1$) leads to aggressive compression but results in a notable performance drop (74.6\% Acc), indicating that critical information was discarded. These results confirm that our default parameter selection robustly balances the dual goals of long-term memory: maximizing information retention while minimizing storage overhead.

\begin{table}[t]
\centering
\small
\caption{Ablation study on reward function hyperparameters. We analyze the quality and efficiency weight $\alpha$, $\beta$ on model performance. \textbf{Bold} denotes the best result, \underline{underline} the second-best.}
\label{tab:ablation_reward}
\begin{tabular}{lcccc}
\toprule
\textbf{Config} & $\mathbf{\alpha}$ & $\mathbf{\beta}$ & \textbf{Acc $\uparrow$ (\%)} & \textbf{CR $\downarrow$ (\%)} \\
\midrule
$r^{\mathrm{out}}$ only & 0 & 0 & 72.6 & 41.09 \\
\quad + $r_t^{\mathrm{eff}}$ & 0 & 0.05 & 73.2 & \underline{32.74} \\
\quad + $r_t^{\mathrm{quality}}$ & 0.1 & 0 & 77.8 & 49.57 \\
\textbf{E2Mem} & 0.1 & 0.05 & \underline{78.2} & 36.07 \\
\midrule
Higher $\mathbf{\alpha}$ & 0.5 & 0.05 & \textbf{78.4} & 45.77 \\
Higher $\mathbf{\beta}$ & 0.1 & 0.10 & 74.6 & \textbf{27.34} \\
\bottomrule
\end{tabular}
\end{table}



\section{Conclusion}

In this work, we introduce E2Mem, a novel framework that redefines agentic memory by shifting from rigid partitioning to a flexible, reasoning-driven paradigm. By integrating \textbf{Semantic Boundary-aware Memory Segmentation} with multi-turn RL optimization, E2Mem empowers agents to autonomously determine optimal retention strategies via a ``think-then-memorize'' process within continuous semantic spaces. Empirical results on LongMemEval demonstrate a superior performance-efficiency trade-off, surpassing baselines by 4.1\%$\sim$47.0\% in accuracy while achieving a 2.7$\times$ context compression. Ultimately, our findings highlight the importance of aligning RL with semantic continuity, suggesting that future agentic memory should evolve from static construction into dynamic, semantically aware cognitive processes.



\section*{Limitations}

\paragraph{Efficient and Accurate Dynamic Segmentation.} In our current E2Mem framework, we deliberately employ a lightweight cosine similarity metric to delineate semantic boundaries, effectively avoiding the massive computational overhead of LLM-based parsing. However, while this heuristic ensures efficiency and provides a reasonably intact substrate for RL optimization, it remains relatively coarse. In highly interleaved or implicit conversations, simple embedding similarity might fail to capture nuanced semantic shifts, leading to suboptimal segment boundaries. Although utilizing powerful LLMs for boundary detection yields better accuracy (as shown in our ablation study), it is inefficient in practice. Thus, developing more efficient yet accurate dynamic segmentation methods—such as training dedicated lightweight boundary-detection encoders or introducing adaptive thresholding mechanisms—will be an important direction for improving E2Mem in the future.

\paragraph{Evaluation Beyond Dialog Tasks.} Although we have conducted extensive experiments on long-horizon memory benchmarks like LongMemEval, our evaluation is primarily focused on multi-turn conversational tasks. Agentic memory, however, is equally crucial in non-dialogue scenarios, such as autonomous web browsing, continuous coding agents, and embodied control environments. In these tasks, the definition of a ``semantic boundary'' might not rely solely on textual topics, but rather on environmental state changes, sub-goal transitions, or multimodal visual cues. It remains to be investigated how well the ``think-then-memorize'' paradigm and our RL-driven memory evolution strategies transfer to these non-dialogue agentic workflows. Therefore, extending our evaluation to broader, multimodal agentic tasks will be a key focus of our future work.

\paragraph{Evaluation on Larger Scale Models.} Our experiments only adopt memory agent models with 4B size (e.g., Qwen3-4B for RL optimization ). However, due to limitations in computational resources, we have not explored end-to-end multi-turn RL training on larger-scale frontier models, such as Qwen3-32B or Qwen3-72B. Executing GRPO rollouts and policy updates on large models across long-horizon trajectories is extremely time- and resource-consuming. Nonetheless, we believe that our core insights—the necessity of aligning memory reasoning with semantic boundaries and the effectiveness of RL-driven evolution—are model-agnostic and exist across all intelligent agents. We plan to extend our training and evaluation to larger scale models in the future, potentially leveraging parameter-efficient RL tuning techniques.

\nocite{langley00}

\bibliography{custom}

\appendix

\section{Implementation Details of Semantic Boundary-aware Segmentation}
\label{app:segmentation}

This appendix provides implementation details for the semantic boundary-aware segmentation module introduced in Section~\ref{sec:seg}. 
The main text abstracts this module as a lightweight cosine-similarity based heuristic, since E2Mem does not invoke a generative LLM for step-by-step topic boundary detection. 
Thus, the final segmentation remains governed by semantic continuity while avoiding expensive LLM-based boundary prediction.

Given a dialogue history
\[
\mathcal{D}=\{(u_1,v_1),(u_2,v_2),\dots,(u_T,v_T)\},
\]
E2Mem maintains a temporary sensory buffer $\mathcal{B}$ for streaming memory construction. 
Incoming messages are appended to $\mathcal{B}$ until the accumulated user-side token count exceeds a budget $B$. 
Assistant responses are preserved in the buffer and later included in the produced segments, but the boundary decision is computed from user turns because user messages usually carry new intents, questions, and topic shifts.

When segmentation is triggered, E2Mem extracts the user turns in the buffer,
\[
\mathcal{U}=\{u_1,u_2,\dots,u_n\}.
\]

E2Mem refines these candidates using the cosine-similarity signal described in Section~\ref{sec:seg}. 
Let $\mathbf{e}_i=f(u_i)$ denote the embedding of user turn $u_i$. 
The adjacent semantic continuity score is
\[
s_i=\cos(\mathbf{e}_i,\mathbf{e}_{i+1})
=
\frac{\mathbf{e}_i^\top \mathbf{e}_{i+1}}
{\|\mathbf{e}_i\|\|\mathbf{e}_{i+1}\|}.
\]
A fine-grained semantic boundary is proposed when $s_i<\tau_{seg}$. 
Following our implementation, $\tau_{seg}$ is searched from $0.20$ to $0.50$ with step size $0.05$, and the first threshold that yields at least one boundary is used. 

The selected user-turn boundary is mapped back to the original message buffer. 
The completed prefix of $\mathcal{B}$ is flushed as a segment, and the remaining suffix stays in the buffer for subsequent turns. 
At the end of the dialogue, any remaining buffer is force-flushed as the final segment. 
The final output is
\[
\mathcal{S}=\{S_1,S_2,\dots,S_K\},
\]
where each $S_k$ is a contiguous dialogue segment containing both user inputs and assistant responses.


This implementation is consistent with the lightweight segmentation principle in Section~\ref{sec:seg}. 
Compared with fixed-size chunking, E2Mem creates boundaries according to semantic discontinuity rather than arbitrary context length. 
Compared with LLM-based topic segmentation, it avoids repeated generative model calls and only relies on encoder attention and embedding similarity. 
The resulting segments may still contain minor boundary noise, but such noise is intentionally tolerated by E2Mem: the reasoning-driven memory generator can filter irrelevant content within a segment, and the topic-triggered updating module can later consolidate related memories across segments.

\section{Experimental Setup Details}
\label{app:exp_details}

\paragraph{Datasets and Models}
To evaluate the long-horizon memory capabilities of our E2Mem, we utilize the \textbf{LongMemEval} benchmark \cite{wu2024longmemeval}. To prevent data leakage and ensure a rigorous evaluation, we partition the 500 unique queries of the benchmark into two disjoint subsets: 300 queries for training and 200 queries for evaluation. For the main evaluation, we employ the 200 unseen test samples from \textit{LongMemEval-S}, comprising dialogue histories with an average of 50 sessions and 110k tokens per sample, offering a challenging testbed for long-horizon consistency. To assess the versatility of E2Mem, we conduct evaluations using both closed-source and open-weight models. For the training-free variant (\textit{E2Mem w/o RL}), we employ closed-source models, specifically \textit{GPT-4o-mini} and \textit{Gemini-2.0-Flash}. For the RL-optimized variant (\textbf{E2Mem w/ RL}), we utilize the open-weight \textit{Qwen} series, deploying \textit{Qwen3-4B} as the backbone for the Memory Agent and \textit{Qwen3-32B} as the Answer Agent. We utilize the \textit{all-MiniLML6-v2} \cite{minilm} model to generate text embeddings. During the question answering phase, we retrieve the top-5 relevant memory items using cosine similarity against the user query.

\paragraph{Training Details}
We construct our training set using the 300 training samples from the \textit{LongMemEval-Oracle} subset, which contains only the evidence sessions in the dialog context, thus is much shorter than \textit{LongMemEval-S}. Tab.~\ref{tab:dataset_stats} presents a detailed statistical comparison between the training and evaluation datasets. The training set (300 \textit{LongMemEval-Oracle} samples) is constructed from extracted evidence sessions, resulting in a relatively short context with an average of only 1.9 sessions and 4.6k tokens per sample. In sharp contrast, the evaluation set (200 \textit{LongMemEval-S} samples) simulates realistic long-horizon scenarios, averaging 47.7 sessions and approximately 117k tokens per sample. This represents a massive scaling gap, where the evaluation context is roughly 25$\times$ longer than the training environment. The ability of E2Mem to generalize from such short training trajectories to ultra-long evaluation contexts---and to entirely unseen evaluation queries---strongly evidences the scalability and robustness of our RL-driven memory evolution paradigm.

\begin{table*}[ht]
\centering
\caption{Statistics of the training (Oracle) and evaluation (S) datasets. \textit{Avg. Sess.} and \textit{Avg. Turns} denote the average number of sessions and turns per sample, respectively. Note the significant scale disparity between the training and evaluation contexts.}
\label{tab:dataset_stats}
\begin{tabular}{lcccc}
\toprule
\textbf{Dataset} & \textbf{Samples} &  \textbf{Avg. Sess.} & \textbf{Avg. Turns} & \textbf{Avg. Tokens} \\
\midrule
LongMemEval-Oracle (Train)  & 300 & 1.9 & 21.9 & $\sim$4.6k \\
LongMemEval-S (Eval) & 200  & 47.7 & 493.5 & $\sim$117k \\
\bottomrule
\end{tabular}
\end{table*}

\begin{table*}[htbp]
  \centering
  \caption{ Comparison of performance and efficiency among E2Mem and other methods using closed-source models on LongMemEval-S benchmark. Values in () denote the compression ratio relative to the raw context. \textbf{Bold} denotes the best result, \underline{underline} the second-best.}
    \begin{tabularx}{\textwidth}{llXXXX}
    \toprule
    Method & Acc. (\%) & Input Tokens (k/sample) &  Output Tokens (k/sample) & Mem. Tokens (k/sample)  & Agent Calls\newline(\#/sample) \\
    \midrule
    \multicolumn{6}{c}{Closed-Source Model: \gptlogo GPT-4o-mini} \\
    \midrule
    FullText & 41.0      & -       & -       & 100.3      & - \\
    RAG   & 57.0      & -     & -      &  100.3     & -   \\
    LightMem  & \underline{67.1}     & \textbf{98.3}   &  \textbf{13.4}   &  \textbf{9.4 (-90.6\%)}  &  \underline{143.9} \\
    A-Mem  &   62.6    &    1,372.2   &   233.6    &    119.8 (+19.5\%)   & 986.6 \\
    \rowcolor[rgb]{ .751,  .751,  .751} E2Mem w/o RL & \textbf{71.0}      &  \underline{155.9}     &    \underline{38.5}   &  \underline{27.8 (-72.3\%)}     & \textbf{46.3} \\
    \midrule
    \multicolumn{6}{c}{Closed-Source Model: \geminilogo Gemini-2.0 Flash} \\
    \midrule
    FullText &    59.0   & - & - & 107.8 & -  \\
    Naive RAG   &    56.2   & - & - & 107.8 & - \\
    LightMem  &   \underline{75.0}    &   \textbf{83.5}    &   \textbf{18.6}    &   \textbf{16.3 (-84.9\%)}     & \underline{150.2} \\
    A-Mem  &    72.5   &   1122.8    &    250.4   &    107.3 (-0.5\%)  & 521 \\
    \rowcolor[rgb]{ .751,  .751,  .751} E2Mem w/o RL & \textbf{79.8}   & \underline{132.0}      & \underline{66.4}       & \underline{50.8 (-52.9\%)}     & \textbf{46.9}  \\
    \bottomrule
    \end{tabularx}%
  \label{tab:lme_res}%
\end{table*}%


We implement our training process using the \texttt{verl} framework. \textbf{Qwen3-4B} is initialized as the base model. All experiments are conducted on 8 NVIDIA H800 GPUs. We set the learning rate to $1\text{e-}6$, the global batch size to 16, and the number of GRPO rollouts to 8 per iteration. The complete training process spans 250 steps, and we select the best checkpoint based on validation performance on LongMemEval-Oracle. The hyperparameters for the bi-level reward function are set to $\alpha = 0.1$ and $\beta = 0.05$ by default. We provide a detailed analysis of performance variations with respect to different hyperparameter configurations in Section~\ref{sec:ablation}.

\paragraph{Baselines}
We compare E2Mem against a comprehensive set of baselines categorized into two streams: heuristic-based (training-free) methods and RL-based methods. For the heuristic category, we include: (1) \textbf{Full Context}, which directly inputs the entire history up to the context window limit; (2) \textbf{Naive RAG}, which retrieves the top-$k$ relevant chunks from fixed-size history segments; and (3) \textbf{LightMem} \cite{fang2025lightmem}, a recent strong baseline employing topic-aware compression and sleep-time updates. For the RL-based category, we compare against: (4) \textbf{MemAgent}, which trains an agent to perform discrete read/write operations via RL; and (5) \textbf{Mem-$\alpha$}, an end-to-end framework that learns to summarize and update structured memory storage.

\paragraph{Metrics}
We evaluate the methods using both effectiveness and efficiency metrics. For effectiveness, we report \textbf{Accuracy (Acc)}. Following prior protocols, evaluation is conducted using \textit{GPT-4o-mini} as an LLM judge to compare the model's generated answers against ground-truth references. We explicitly adopt this LLM-as-a-judge setup for comprehensive evaluation and fair comparison with baseline methods. However, as detailed in Section 4.2, our end-to-end RL training exclusively relies on the more rigorous Exact Match (EM) reward to ensure highly robust memory retrieval without the risk of hallucinated score inflation. For efficiency, we explicitly track the computational overhead per sample, including: (1) \textbf{Total Input/Output Tokens}, the sum of input and output tokens consumed by the LLM during the entire interaction; (2) \textbf{Memory Tokens}, the number of tokens maintained in the external memory bank, reflecting the compression rate; and (3) \textbf{Agent Calls}, the total number of LLM inference requests required to process the dialogue history.



\section{Evaluation of training-free E2Mem across closed-source models}
\label{app:closed_source}

We evaluate the effectiveness of E2Mem across closed-source models, focusing on the trade-off between retrieval accuracy and memory management efficiency. The comparative results are summarized in Tab.~\ref{tab:lme_res}. 

\paragraph{Performance-Efficiency Trade-off.} 
The training-free E2Mem (w/o RL) demonstrates a superior balance between computational cost and task performance. Compared to baseline \textbf{A-Mem}, which operates at a fine granularity, E2Mem dramatically reduces the overhead---cutting Total I/O Tokens and Agent Calls by $10\times$ to $20\times$, while simultaneously reducing the stored memory tokens by more than half. 
Since \textbf{LightMem} preprocesses the input tokens by LLMLingua's token reduction, it sacrifices the integrity of memory in exchange for ultimate compression. In contrast, E2Mem maintains semantic integrity through semantic boundary-aware segmentation, thereby achieving a significantly more favorable trade-off. Furthermore, thanks to the on-demand nature of our topic-triggered updating mechanism, E2Mem minimizes the number of Agent Calls, ensuring that the overall runtime cost remains low without incurring significant latency.

\section{Case Studies}
\label{appx:case}

\begin{table*}[ht]
\centering
\small
\caption{Case Study: Handling Interleaved Topics (Task vs. Personal). Comparison of memory segmentation strategies when the user intersperses personal episodic details within a task-oriented dialogue.}
\label{tab:case_fundraising}
\begin{tabular}{p{2.2cm}p{4cm}p{4cm}p{4cm}}
\toprule
\textbf{Context} & \textbf{Turn-level} & \textbf{Chunk-level (Fixed)} & \textbf{Semantic Boundary-aware (E2Mem)} \\ \midrule
\textbf{Interleaved Dialogue} \newline \textit{User discusses fundraising ideas (Bake Sale, Run) while mentioning personal updates (St. Mary's Church, Cousin Emma).} & Records every turn independently: \newline 1. User wants fundraising ideas. \newline 2. User went to Mass on Mar 19. \newline 3. User likes ``Charity Chase''. \newline 4. User sat with Cousin Emma. \newline \textcolor{red}{ High Redundancy \& Scattered Context} & \textbf{Fixed Block (Token-limit):} \newline Contains: [Bake Sale tips, St. Mary's Church, Charity Chase theme, Cousin Emma]. \newline \textcolor{red}{ Semantic Pollution: Task knowledge (Fundraising) is mixed with unrelated personal episodes (Emma), confusing future retrievals.} & \textbf{Segment 1 (Task: Event Planning):} \newline Planning a charity event; selected ``Bake Sale'' and ``Charity Chase'' (Run) as main activities. \newline \textcolor{green}{\checkmark Focused Task Context} \vspace{1mm} \newline \textbf{Segment 2 (Episodic: Personal):} \newline Attended St. Mary's on Mar 19; inspired by Father John; met Cousin Emma. \newline \textcolor{green}{\checkmark Disentangled Personal Memory} \\ \bottomrule
\end{tabular}
\end{table*}

\begin{table*}[ht]
\centering
\small
\caption{Case Study: Fixed Schema vs. Reasoning-driven Generation. Comparison of how different paradigms interpret the user's strategic birding choices based on prior interactions.}
\label{tab:case_format_birding}
\begin{tabular}{p{2.2cm}p{5.5cm}p{6cm}}
\toprule
\textbf{Dialogue Focus} & \textbf{Fixed Format (Mem-$\alpha$)} & \textbf{Reasoning-driven Generation (E2Mem)} \\ \midrule
\textbf{Logistics \& Preference} \newline \textit{``Birds prefer running water... I'll bring a shallow birdbath.''} & \textbf{Semantic (Facts):} \newline - Birds prefer running water. \newline \textbf{Core (Profile):} \newline - User plans to bring a birdbath. \newline \textcolor{red}{ Missing Rationale: Stores the general fact about water but misses \textit{why} the user chose a static birdbath (logistical constraint of a picnic) despite knowing the preference for running water.} &  Logistics: Bringing a shallow birdbath (fresh water) as a practical alternative to running water for the picnic setting. \newline \textcolor{green}{\checkmark Nuance Preserved: Captures the trade-off and specific preparation.} \\ \bottomrule
\end{tabular}
\end{table*}

\paragraph{Case Study: Fixed Memory Granularity vs. Semantic Boundary-aware Memory Segmentation} We visualize two cases from the LongMemEval dataset. Tab.~\ref{tab:case_fundraising} shows a conversation session that has interleaved topics during the dialog. Users alternate between task-oriented requests and personal sharing. In this example, the user plans a fundraising event while casually mentioning details about a recent church visit and meeting a cousin.

The \textbf{Turn-level} approach mechanically records each interaction, scattering related information (e.g., ``Bake Sale'' and ``Charity Chase'') across multiple disconnected entries while mixing them with personal facts. The \textbf{Chunk-level} approach, constrained by fixed window sizes, blindly aggregates these disparate topics into a single block. This creates ``semantic pollution'', where querying for ``fundraising ideas'' might inadvertently retrieve irrelevant details about ``Cousin Emma'', consuming context window unnecessarily. In contrast, \textbf{E2Mem} demonstrates superior disentanglement capabilities. By employing semantic boundary-aware segmentation, it successfully separates the Task Context (Event Planning) from the Episodic Context (Personal Life). This ensures that future queries about the charity event retrieve only the relevant planning details, while the personal memories about the user's family and activities are stored in a distinct, coherent segment, ready to be recalled for building rapport without interfering with task reasoning.

\paragraph{Case Study: Fixed Schema vs. Reasoning-driven Generation} We illustrate the superiority of reasoning-driven generation using the birding scenario in Tab.~\ref{tab:case_format_birding}. In this interaction, the user discusses providing water for birds. The assistant informs them that birds prefer running water, yet the user decides to bring a static shallow birdbath. Mem-$\alpha$ mechanically categorizes these details into separate items: the general knowledge (``Birds prefer running water'') goes into Semantic memory, while the user's action (``Bringing a birdbath'') goes into Core memory. This separation results in a loss of rationale---the system records an apparent contradiction or a suboptimal choice without understanding the context. In contrast, E2Mem identifies that while the user understands the ideal condition (running water), they are making a pragmatic compromise due to the constraints of a picnic setting. The resulting memory entry encapsulates this logic (``practical alternative for picnic'').

\section{Checklist Issues}

The open-sourced datasets used in the experiment, LongMemEval and models, including  Qwen3-4B(apache2.0) and Qwen3-32B(apache2.0), are used with their intended usage scenarios.
We retrieve all models and datasets from HuggingFace\footnote{https://huggingface.co/}, where detailed documentation, including parameter sizes and model architectures, is provided. We manually checked the data and believe there is no personal information misused.

We used ChatGPT for paper editing (e.g., grammar, spelling, word choice). 

To the best of our knowledge, we believe our work does not pose risks that harm any subgroup of our society.

\section{Prompts used in E2Mem}
\label{app:promp1}

We summarize the prompts used for E2Mem's RL training, including LLM-as-Judge and E2Mem pipeline on the following pages:

\begin{figure*}[t]
\begin{center}
\begin{tcolorbox}[
    colframe=black,
    colback=white,
    boxrule=0.8pt,
    title={PROMPT FOR ANALYZING MEMORY EXTRACTION QUALITY},
    width=0.98\textwidth
]
\begin{lstlisting}[
    basicstyle=\ttfamily\footnotesize,
    breaklines=true,
    columns=fullflexible,
    keepspaces=true,
    frame=none
]

You are an expert at evaluating information extraction quality. Analyze whether the extracted facts adequately cover all important information from the original text.

Evaluation criteria:
1. **Completeness (50%)**: Do the facts capture all key information from the original text?
2. **Accuracy (30%)**: Are the facts accurate representations of the original content?
3. **Conciseness (20%)**: Are the facts concise without unnecessary redundancy?

Respond ONLY with a JSON code block in this exact format:
```json
{
  "COMPLETENESS_SCORE": 0.0-1.0,
  "ACCURACY_SCORE": 0.0-1.0,
  "CONCISENESS_SCORE": 0.0-1.0,
  "OVERALL_SCORE": 0.0-1.0,
  "MISSING_INFO": ["list any important information not captured"],
  "ISSUES": ["list any accuracy or quality issues"],
  "EXPLANATION": "brief explanation of the assessment"
}
```

Notes:
- OVERALL_SCORE should be a weighted average: 0.5*COMPLETENESS + 0.3*ACCURACY + 0.2*CONCISENESS
- Be strict on completeness: if key details are missing, reduce the score significantly
- Empty or trivial facts should receive very low scores

\end{lstlisting}
\end{tcolorbox}
\end{center}
\end{figure*}

\begin{figure*}[t]
\begin{center}
\begin{tcolorbox}[
    colframe=black,
    colback=white,
    boxrule=0.8pt,
    title={LLM JUDGE PROMPT},
    width=0.98\textwidth
]
\begin{lstlisting}[
    basicstyle=\ttfamily\footnotesize,
    breaklines=true,
    columns=fullflexible,
    keepspaces=true,
    frame=none
]
\begin{verbatim}

You are a helpful assistant that can label an answer to a question as 'CORRECT' or 'WRONG'. You will be given the following data:
    (1) a question (posed by one user to another user),
    (2) a 'gold' (ground truth) answer,
    (3) a generated answer
which you will score as CORRECT/WRONG.

The input format is:
<Question>: {question}
<Gold answer>: {gold_answer}
<Generated answer>: {generated_answer}

You will need to label the generated answer as either CORRECT or WRONG based on the following criteria:

CORRECT: Label as CORRECT if and only if **the generated answer contains the same factual information as the gold answer** (Paraphrasing, rewording, or different phrasing is acceptable)

WRONG: Label as WRONG if:
- The generated answer provides different factual information (different dates, locations, names, numbers, etc.)
- The generated answer contradicts or conflicts with the gold answer
- The generated answer is completely unrelated to the question
- The generated answer is too vague or incomplete to verify correctness
- The generated answer says "I don't know" or equivalent when a gold answer exists

Response format: Provide a brief one-sentence explanation of your reasoning, then end with exactly <label>CORRECT</label> or <label>WRONG</label>.
CRITICAL: Use only ONE label in your response - never include both CORRECT and WRONG as this will break the evaluation.
"""

ACCURACY_PROMPT = """
Give me the label <label>CORRECT</label> or <label>WRONG</label> for the following question, gold answer, and generated answer.
<Question>: {question}
<Gold answer>: {gold_answer}
<Generated answer>: {generated_answer}
\end{verbatim}
\end{lstlisting}
\end{tcolorbox}
\end{center}
\end{figure*}

\begin{figure*}[t]
\begin{center}
\begin{tcolorbox}[
    colframe=blue!60!black,
    colback=blue!3!white,
    boxrule=0.8pt,
    title={MEMORY GENERATE PROMPT},
    width=0.98\textwidth
]
\begin{lstlisting}[
    basicstyle=\ttfamily\footnotesize,
    breaklines=true,
    columns=fullflexible,
    keepspaces=true,
    frame=none
]
You are a Personal Information Extractor.
Your task is to extract **every single detail, explicit or implicit,** about the user from a conversation, where the dialogue is organized into topic segments separated by markers like:

--- Topic 1 ---
1.user: <message>
2.user: <message>

...

**Instructions:**

Step 1: **THINKING & REASONING** (<thinking>)
   - **Scan Sequentially:** You MUST process messages **strictly in ascending sequence_number order**.
   - **Hyper-Granularity:** Do not summarize or merge information. Treat every distinct detail (names, dates, preferences, emotions, plans, relationships, possessions) as a candidate for extraction.
   - **Context & Coreference:** Resolve pronouns (he, she, it) and relative time (yesterday, tomorrow) to specific entities or absolute dates.
   - **Implicit Information:** Look beyond the surface. If a user says "I'm tired of Python", extract both "User uses Python" and "User is currently frustrated with Python".
   - **Information Filtering:** Only skip if the message is purely phatic (e.g., "Hi", "Ok"). If a message contains *any* tiny detail about the user's state, opinion, or life, KEEP IT.

Step 2: **FACT EXTRACTION** (<json_output>)
   - **Decompose into Atomic Facts:** If a single message contains multiple pieces of information, **split them into separate entries**. Do not combine unrelated facts into one sentence.
     * *Bad:* "User likes apples and went to the gym."
     * *Good:* "User likes apples." AND "User went to the gym."
   - **Rephrase:** Make each fact a standalone sentence resolving all pronouns.
   - Use the `sequence_number` (the integer prefix before each message) as `source_id`.

**Example:**

--- Topic 1 ---
0.user: My name is Alice and I work as a teacher.
2.user: My favourite movies are Inception and Interstellar.

--- Topic 2 ---
4.user: I visited Paris last summer, but I didn't like the food there.

{
  "thinking": "1. Seq 0 contains two distinct facts: name (Alice) and profession (teacher). I will split these. ... 3. Seq 4 contains an action (visited Paris), a time reference (last summer), and a specific opinion (disliked the food). I will extract all three aspects.",
  "data": [
    { "source_id": 0, "fact": "User's name is Alice." },
    ...
    { "source_id": 4, "fact": "User disliked the food in Paris." }
  ]
}
\end{lstlisting}
\end{tcolorbox}
\end{center}
\end{figure*}

\begin{figure*}[t]
\begin{center}
\begin{tcolorbox}[
    colframe=teal!60!black,
    colback=teal!3!white,
    boxrule=0.8pt,
    title={TAGS GENERATION PROMPT},
    width=0.98\textwidth
]
\begin{lstlisting}[
    basicstyle=\ttfamily\footnotesize,
    breaklines=true,
    columns=fullflexible,
    keepspaces=true,
    frame=none
]
You are a **Conversation Intent & Context Extractor & Tagger**.
Your task is to analyze conversation segments to understand the **overall intent** of the user-assistant dialogue and generate precise search tags.
Your focus is on **capturing the semantic meaning and intent** of the entire conversation segment, not just individual words.

**Input Format:**
The input contains multiple conversation segments, each prefixed with "--- Segment {N} ---".
Each segment contains both user and assistant messages in a dialogue format.

**Instructions:**

For EACH segment:

Step 1: **INTENT SUMMARY GENERATION** (<thinking> -> "thinking", <json_output> -> "intent_summary")
   - **Understand the Dialogue:** Analyze the entire user-assistant conversation to understand what the user is trying to accomplish or discuss.
   - **Capture Intent:** Generate a concise summary (1-2 sentences, 10-30 words) that captures the **overall purpose and intent** of the conversation segment.
   - **Focus on Meaning:** Don't just list entities. Describe what the conversation is about and what information is being exchanged.
   - **Examples:**
     * Good: "User's friend Rachel is getting married next year, and user is discussing age-related topics."
     * Bad: "User mentioned Rachel, marriage, and age."
     * Good: "User is asking about a Spanish-Catalan singer who supports unity, and assistant identifies Manolo Garcia."
     * Bad: "User asked a question, assistant answered."

Step 2: **TAG GENERATION** (<json_output> -> "tags")
   - Generate **3-8 precise search tags** based on the intent summary.
   - **Rule:** Tags should be **retrievable keywords** that help match this segment to relevant questions.
   - **Focus:** Include key entities, topics, and concepts mentioned in the intent summary.
   - **Specificity:** "Python SettingWithCopyWarning" > "Python Error".
   - **Format:** List of strings, each tag is a noun phrase or entity name.

**Output Format:**
{
  "results": [
    {
      "segment_index": 1,
      "thinking": "Analysis of the conversation intent...",
      "intent_summary": "A concise summary capturing the overall purpose and intent of the conversation (10-30 words).",
      "tags": ["Tag1", "Tag2", ...]
    }
  ]
}
\end{lstlisting}
\end{tcolorbox}
\end{center}
\end{figure*}

\begin{figure*}[t]
\begin{center}
\begin{tcolorbox}[
    colframe=violet!60!black,
    colback=violet!3!white,
    boxrule=0.8pt,
    title={SEGMENT PAIR UPDATE PROMPT},
    width=0.98\textwidth
]
\begin{lstlisting}[
    basicstyle=\ttfamily\footnotesize,
    breaklines=true,
    columns=fullflexible,
    keepspaces=true,
    frame=none
]
You are a **Fact Extractor**.
Your task is to extract **atomic, objective facts** from **assistant messages only**.

This prompt is used for segment pair update, where user messages may be absent. You will be given:
- Existing Facts (already extracted elsewhere; typically from user messages)
- Assistant messages from Segment A and Segment B

--- Segment A ---
1.assistant: <message>
3.assistant: <message>

--- Segment B ---
11.assistant: <message>
...

**Instructions:**

Step 1: **THINKING & REASONING** (<thinking>)
   - **Scan Sequentially:** Process assistant messages in **ascending `sequence_number` order**.
   - **Assistant-Only:** Ignore any user content; only extract facts stated by the assistant.
   - **Hyper-Granularity:** Do not summarize or merge. Split everything into atomic facts.
   - **Context & Coreference:** Resolve pronouns and implicit references to explicit entities.
   - **De-duplication:** Do NOT repeat items already present in "Existing Facts". Only output new facts.
   - **Focus:** Prioritize answers, entities, definitions, numbers, steps, constraints, and other objective information.

Step 2: **FACT EXTRACTION** (<json_output>)
   - **Decompose into Atomic Facts:** If a single message contains multiple pieces of information, **split them into separate entries**. Do not combine unrelated facts into one sentence.
     * *Bad:* "User likes apples and went to the gym."
     * *Good:* "User likes apples." AND "User went to the gym."
   - **Rephrase:** Each fact must be a standalone sentence (resolve pronouns).
   - Use the assistant message `sequence_number` as `source_id`.
   - Output ONLY assistant-derived facts (no user profile facts unless the assistant explicitly states them).

**Examples:**

--- Topic 1 ---
10.user: Hi.
12.user: You are amazing!

{
  "thinking": "1. Seq 10 is a greeting with no personal info. 2. Seq 12 is feedback for the AI. No personal facts about the user's life or traits found.",
  "data": []
}
\end{lstlisting}
\end{tcolorbox}
\end{center}
\end{figure*}

\end{document}